%% file: main.tex
\documentclass[preprint,11pt,a4paper,authoryear]{elsarticle}
\usepackage[a4paper,margin=30mm,top=27mm,bottom=29mm]{geometry}
\usepackage{tikz}
\usepackage{needspace}
\usepackage{etoolbox}
\pretocmd{\section}{\Needspace{7\baselineskip}}{}{}
\pretocmd{\subsection}{\Needspace{6\baselineskip}}{}{}
\definecolor{ink}{HTML}{193C51}
\definecolor{mixed}{HTML}{7FBDB7}
\definecolor{nonecorrect}{HTML}{E7EBEE}
\usepackage{caption}
\usepackage[T1]{fontenc}
\usepackage{amsmath,amssymb,booktabs,graphicx,float,microtype,xcolor}
\usepackage{hyperref}
\hypersetup{colorlinks=true,linkcolor=blue!45!black,citecolor=blue!45!black,urlcolor=blue!45!black}
\hypersetup{pdftitle={Fine-Tuning Language Models for Quantifier Elimination: Accuracy and Instability},
  pdfkeywords={quantifier elimination, dense linear orders, language models, paired evaluation, semantic equivalence}}
\providecommand{\doi}[1]{\href{https://doi.org/#1}{\path{#1}}}
\makeatletter
\def\ps@pprintTitle{%
  \let\@oddhead\@empty\let\@evenhead\@empty
  \let\@oddfoot\@empty\let\@evenfoot\@empty}
\makeatother
\begin{document}
\begin{frontmatter}
\title{Fine-Tuning Language Models for Quantifier Elimination:\\
Accuracy and Instability}
\author[tec]{Juan Felipe Carmona\corref{cor1}}
\ead{jf.carmona@tec.mx}
\author[laguna]{Jorge Cely}
\ead{celyje@gmail.com}
\author[tec]{Yiby Karolina Morales}
\ead{yk.morales@tec.mx}
\cortext[cor1]{Corresponding author.}
\address[tec]{Tecnologico de Monterrey}
\address[laguna]{Laguna AI}
\begin{abstract}
Quantifier elimination replaces a formula containing \emph{there exists}
or \emph{for all} with an equivalent formula without quantifiers. We study
how well two language models perform this task in dense linear orders
without endpoints. We fine-tuned both models on 1,870 input--target pairs
and evaluated them on 200 formulas from held-out structural families. For answers in the
required format, we checked equivalence on every ordering of the free
variables, including ties, and used Z3 to search for counterexamples.
Accuracy rose from 24.0\% to
59.8\% for Qwen3.6 and from 24.5\% to 57.7\% for NVIDIA
Nemotron-3.5-Lightning. We evaluated each base model once per input
and averaged three fine-tuning runs per model.
How often does the choice of quantifier matter? In an exploratory
analysis, 113 of the 200 formulas retained their meaning under every
reassignment of existential and universal quantifiers. On the other
87, Qwen improved from 6.9\% to 44.1\% and Nemotron from 5.7\% to
42.1\%. A rule that substitutes the lowest-indexed free variable for every
bound variable solved 73.5\% of all problems and 39.1\% of these 87.
On this subset, both 95\% paired bootstrap intervals for the differences
in accuracy between the fine-tuned models and the rule included zero.
On inputs with reordered conjunctions and disjunctions, average
accuracy was 2.2 percentage points lower for each model.
Across 600 pairs of original and reordered inputs per model,
correctness changed in 26.8\% of pairs for Qwen and 33.5\% for Nemotron. Correctness also varied on an identical input in development,
so we cannot isolate the effect of reordering.
\end{abstract}
\end{frontmatter}

\section{Introduction}
\label{sec:introduction}
Quantifier elimination (QE) consists of finding, for a formula containing quantifiers, an equivalent formula without quantifiers. In this work, we study whether language models can learn to perform this task through fine-tuning. We also study whether their answers remain correct when a formula is presented in different but equivalent ways.

We work in the theory of dense linear orders without endpoints (DLO). A linear order is dense if there is another element between any two distinct elements. It has no endpoints if it has neither a smallest nor a largest element. The real numbers with the usual order provide an example. In DLO, every formula built from order and equality can be expressed by an equivalent quantifier-free formula \citep{marker2002model,nykanen2004dlo}.

\Needspace{7\baselineskip}
For example, consider the formula
\[
\exists z\,(x<z\land z<y).
\]
It states that there is an element strictly between $x$ and $y$. In DLO, this is equivalent to $x<y$. Thus, a correct quantifier-free answer to the formula is $x<y$. Another correct answer is $\neg(y<x\lor x=y)$. What matters is that the answer be quantifier-free and have the same meaning.

To construct the dataset, we started with quantifier-free formulas and introduced quantifiers by replacing subformulas with equivalent quantified formulas. In this way, we obtained quantified inputs while keeping a known quantifier-free answer for each one. We checked equivalence both by considering the possible orderings and equalities of the variables and by using Z3. \ref{app:diverse-construction} describes the construction in more detail.

We fine-tuned Qwen3.6 and NVIDIA Nemotron-3.5-Lightning on 1,870 quantified formulas and evaluated them on a separate set of 200 formulas. To reduce overlap in structure between training and evaluation, we grouped related formulas into families and assigned each family in the original development pool to a single split (\ref{app:diverse-construction}). The final evaluation formulas come from families separated from those used in training, validation and development.

We tested each formula in the final evaluation set in three ways. We used the original formula, a version with renamed bound variables and standardized equality ordering, and a version with reordered conjunctions and disjunctions. The three presentations have the same meaning and therefore share the same quantifier-free answer. A response was considered correct if it satisfied the output requirements and was equivalent to that answer.

Across three fine-tuning runs per model, accuracy on the original final evaluation formulas increased from 24.0\% to 59.8\% for Qwen and from 24.5\% to 57.7\% for Nemotron. When we required a correct response to all three presentations of a formula within the same run, the corresponding proportions were 40.8\% and 34.8\%.

How much do these results tell us about the use of quantifiers? In the example above, substituting $x$ for $z$ gives $x<x\land x<y$, which is always false. Yet replacing every bound variable by the free variable with the smallest index gives a correct answer on 147 of our 200 problems. On the 53 problems where this rule fails, both fine-tuned models answer about four out of ten correctly. We also ask a separate question about the inputs themselves. For how many of them could changing the quantifiers change the answer? We find that this is possible for only 87 of the 200 formulas (Section~\ref{sec:substitution}).

We also compared the answers to each formula with the answers to its alternative presentations. This allows us to see cases where a model answers the original correctly but fails on an equivalent version, as well as cases where the reverse happens. We use \emph{instability} to describe these observed changes in correctness. In the development set, two reordered inputs were identical to their originals. For one of them, correctness varied between evaluations. This observation limits what we can conclude about the extent to which rewriting itself causes the observed changes.

The primary comparison, data splits, training settings and model-selection rule were fixed before collecting model outputs. The substitution rules, the analysis of quantifier choice and the analyses by formula complexity and properties of the quantifier-free answers are exploratory.

\Needspace{10\baselineskip}
\section{Related work}
\label{sec:background}

\paragraph{Metamorphic testing and equivalent rewrites}
Metamorphic testing examines how the output of a system changes when its input is transformed in a specified way \citep{chen2018metamorphic}. For example, PutnamGAP \citep{hao2025putnamgap} evaluates language models on mathematically equivalent variations of competition problems. In a setting closer to ours, \citet{thatikonda2026surface} apply label-preserving edits to symbolic representations of first-order logic and constraint satisfaction problems, translate them back into natural language and count transitions from correct to incorrect answers and vice versa. Their flip rate corresponds to the correctness-change rate we use below.

\citet{zhou2026lgmt} use logical equivalences to test consistency across related inputs. In mathematics, \citet{thomas2026forminv} examine the validity of equivalent rewrites and how often a correct answer is lost across presentations. Scoring can itself affect estimates of sensitivity when a test rejects different wordings of a correct answer \citep{hua2025flaw}.

In QE, the model must produce a formula. Two quite different answers can both be correct, and two answers that agree on many assignments can still be inequivalent. We check each answer against the same target on \emph{every} ordering and equality pattern of the free variables. This lets us compare correctness across presentations without having to choose a preferred form of the answer.

\paragraph{Learning symbolic transformations}
One way to obtain training examples is to start with the answer. For instance, \citet{lample2020symbolic} generate integration problems by differentiating a function and asking a model to recover an antiderivative. We start with a quantifier-free formula and introduce quantifiers by successive substitutions. We can then check any proposed answer because DLO admits exact, algorithmic quantifier elimination \citep{nykanen2004dlo}. To adapt the models to this task, we use low-rank adaptation (LoRA) \citep{hu2022lora}.

\paragraph{Systematic generalization and shortcut learning}
A model can exploit statistical shortcuts even when it appears to have learned a compositional rule \citep{geirhos2020shortcut,zhao2024trap,wang2024grokking}. This problem arises in tasks requiring systematic generalization \citep{gontier2020systematic,anil2022length}, where a model must apply learned rules to novel combinations. SCAN \citep{lake2018scan} evaluates a model's ability to handle \textit{recombinations} of learned primitives (e.g., executing a novel combination of known commands). Similarly, CFQ \citep{keysers2020cfq} highlights the critical distinction between overlap in basic elements and overlap in their \textit{combinations}, demonstrating that models can fail on new combinations even when they know the individual parts. 

We draw on this distinction in grouping formulas into \emph{structural families}. A test formula may express a condition already seen in training, but it must come from a different family. All splits share the same grammar and library of equivalences. A model can therefore improve on new families while still relying on regularities of the construction. The substitution rule in Section~\ref{sec:substitution} illustrates one such regularity.

\Needspace{23\baselineskip}
\section{Benchmark}
\label{sec:benchmark}
Each dataset item pairs a quantified input formula with a verified
quantifier-free reference answer, called its \emph{target}.
\input{sections/diverse_benchmark.tex}

\subsection{Paired correctness}
\label{sec:paired}

For each model and source formula, we compare its response to the original input
with its response to one of the two equivalent variants, Rename or
Reorder. Each response is scored against the same quantifier-free target.
Both responses may be correct, only the original may be correct,
only the variant may be correct, or both may be incorrect. We call the second outcome a \emph{loss}
and the third a \emph{paired gain}. The first records success on both
presentations, while the last records failure on both, even when the
two incorrect answers have different meanings. We perform these
comparisons separately for each model and each type of variant.

For $N$ equally weighted original--variant pairs, let $G$ be the number
of paired gains and $L$ the number of losses. We define
\[
\begin{aligned}
\text{accuracy change} &= \frac{G-L}{N},\\
\text{correctness-change rate} &= \frac{G+L}{N}.
\end{aligned}
\]
The first quantity measures the net change in accuracy between the
variant and the original. The second measures how often correctness
changes in either direction. Multiplying the first by $100$ expresses
the result in percentage points, while multiplying the second by $100$
gives a percentage. For example, if $N=100$, $G=12$ and $L=9$, the
variant has a net accuracy gain of $3$ percentage points, but correctness
changes in $21\%$ of the pairs. Thus, a small net accuracy change can
coexist with frequent changes in which problems the model answers
correctly. These measures describe the paired evaluation outcomes.

We combine the paired results from the three fine-tuning runs, giving
equal weight to each eligible source formula in each run. A source
formula is one original problem together with its variants, and each
seed identifies a separately trained version of the model. To estimate
uncertainty, we resample whole structural families rather than
individual formulas, keeping related sources, their presentations and
their trained results together. The base model is evaluated once on
each input, whereas the three fine-tuning runs provide three separate
responses to that same input. We therefore record each base response
only once, rather than counting it three times to match the trained
runs. In two development cases, Reorder leaves the input text
unchanged. We retain these cases as controls for comparing repeated
evaluations of identical inputs, but exclude them when measuring
correctness changes associated with changes in the input text. The
development comparison of changed-text reorderings therefore uses
378 sources rather than all 380.

\section{Experiment}
\label{sec:design}
\input{sections/diverse_design.tex}

\input{sections/diverse_results.tex}
\input{sections/diverse_discussion.tex}

\section*{Data and code availability}
The benchmark datasets, 18,300 recorded model responses and analysis code
are available on \href{https://github.com/jfcarmonag/qe-dlo-reproducibility}{GitHub}.
Version 1.0.0 is archived on Zenodo
(\doi{10.5281/zenodo.25427920}).
\section*{Declaration of generative AI and AI-assisted technologies}
The authors used AI-generated code for the experiment and analysis. They also used OpenAI Codex for code review, verification,
critical feedback, drafting and language editing. The authors are responsible for
verifying the analyses, references and claims and approving the submitted text.
\section*{Declaration of competing interest}
The authors declare no competing interests.
\clearpage
\appendix
\input{sections/diverse_technical_details.tex}

\section{Completeness of recursive order-type verification}
\label{app:order-types}
\input{sections/order_type_proof.tex}

\input{sections/diverse_supporting_results.tex}
\begingroup
\sloppy
\small
\setlength{\bibsep}{1.6pt plus .5pt}
\bibliographystyle{elsarticle-harv}
\bibliography{references}
\endgroup
\end{document}

%% file: sections/diverse_benchmark.tex
% Integrated manuscript section.
\subsection{Constructing quantified formulas with known quantifier-free targets}
\label{Constructing Quantified}

We begin by sampling a quantifier-free target formula built from order and
equality atoms using negation, conjunction, disjunction and implication.
We then construct a quantified input by repeatedly replacing a subformula
with an equivalent formula containing one additional quantifier. For example, in dense linear orders, starting from
\[
\varphi_0(x,y):=(x<y)\lor(x=y),
\]
we can replace the subformula \(x<y\) to obtain
\[
\varphi_1(x,y):=
\bigl(\exists z(x<z\land z<y)\bigr)\lor(x=y).
\]
Replacing the subformula \(z<y\) in turn gives
\[
\varphi_2(x,y):=
\bigl(\exists z(x<z\land \exists w(z<w\land w<y))\bigr)
\lor(x=y).
\]
Each step introduces exactly one quantifier and preserves equivalence, so the resulting quantified input \(\varphi_2\) is equivalent to the original quantifier-free target \(\varphi_0\).
Repeating this process produces inputs with up to four
quantifiers, including quantifiers nested inside Boolean branches.

We generate candidate replacements using order and equality atoms, the
four Boolean connectives, and existential and universal quantifiers,
subject to restrictions on formula complexity. Of the 4,096 proposals,
2,027 distinct quantified formulas are retained after semantic
verification.

To compare their meanings, we consider all possible \emph{weak order
types} of their free variables. A weak order type specifies the relative
order and equality relations among those variables. For instance, with
two variables $x$ and $y$, the three possibilities are $x<y$, $x=y$ and
$y<x$.

We group formulas into the same \emph{semantic class} when they have the
same number of syntactically free variables and agree on every possible
weak order type, allowing the free variables to be renamed. Thus, a
semantic class is determined by the complete pattern of truth values
across all weak order types, not by a single pattern. The 2,027 formulas
form 162 semantic classes. Of these, 152 are nonconstant classes,
comprising 633 formulas. The remaining ten classes are the two constant
truth values at each of the five possible arities, from zero to four.

For each replacement, we match the meaning and free variables of the
selected subformula. We rename bound variables in the replacement when
necessary to ensure that its quantifiers do not bind variables that are
meant to remain free. We verify both the equivalence of the replacement
and the equivalence of the resulting whole formula to its original
target.

Equivalence is checked in two ways. First, a recursive evaluator compares
truth values across all relevant weak order types, accounting for
quantified variables. Second, Z3 checks whether the formulas can disagree
over the real numbers with order and equality \citep{demoura2008z3}. The
correspondence between these checks and DLO is established in \ref{app:order-types}.
Only candidates certified by both procedures are retained.

The main dataset excludes syntactically vacuous quantifiers, whose bound
variables do not occur free in their bodies. Such candidates are retained
separately as a record of rejected construction steps. Constant targets and inputs already
containing a subformula equivalent to the target remain eligible, and
we record these properties for later analysis. \ref{app:diverse-construction} provides the
construction limits and sampling details.

\subsection{Measuring formula complexity}
\label{Measuring formula}

\Needspace{13\baselineskip}
Let $Q$ be the total number of quantifiers in the input formula. Let $A$
be the largest number of switches between existential and universal
quantifiers along a single path through its syntax tree, after conversion
to negation normal form. This conversion removes implication and moves
negations to atoms, switching the kind of a quantifier when a negation
passes through it. For example, a path with $\exists,\forall,\exists$
has two switches, whereas a path with three existential quantifiers has
none. Quantifiers in distinct branches are not counted together when
computing $A$, because no single path passes through both branches. For
instance, in
\[
(\exists x\, x<y)\land(\forall z\, y<z),
\]
we have $Q=2$ but $A=0$. Each branch contains only one quantifier, so
neither branch contains a switch. By contrast,
$\exists z\,\neg\exists w\,(w<z)$ becomes
$\exists z\,\forall w\,\neg(w<z)$ in negation normal form. Its two
quantifiers lie along the same path and switch once, so $Q=2$ and
$A=1$.

The benchmark balances the ten possible combinations
$Q=1,\ldots,4$ and $A=0,\ldots,Q-1$. We also record several additional
measures to describe the input formulas. These include the number of
nodes in the formula's syntax tree, which measures its overall syntactic
size, the greatest number of quantifiers nested along a single path,
and the number of distinct free variables. We record both the total number of connective
occurrences and the number of different connective types present. The
four types are negation, conjunction, disjunction and implication. We
also count implications separately.

Finally, we record the size of the fixed target, measured by the number
of nodes in its syntax tree. This measures the syntactic complexity of
the original quantifier-free formula, separately from the quantified
input given to the model.

\subsection{Separating structural families}
\label{Separating structural}

A construction root is the quantifier-free formula from which a sequence
of substitutions starts. Formulas belong to the same family if they share
a construction root or are connected through identical or near-duplicate
structures. Before comparing structures, we account for variable renaming,
the order of the two sides of equalities, and the order and grouping
of conjunctions and disjunctions. To
identify near duplicates, we collect the subtrees rooted at each node
of the normalized tree, truncated at heights one, two and three. We
record the height with each subtree and discard duplicates. Two
formulas are neighbors if the intersection of their feature sets has
at least 90\% as many elements as their union (Jaccard similarity
at least $0.9$). Families are the connected components obtained
by linking common roots, identical structures and these neighbors.
In particular,
we perform this grouping over all candidates in the development pool, including those not
eventually selected for the dataset. An unselected candidate can therefore
connect two selected formulas by being structurally related to each of them. In this
case, both selected formulas belong to the same family, even though the
intermediate candidate is not included in the dataset. We allocate each
entire family to a single split to prevent related formulas from appearing
across the training, validation and development-test sets.

A \emph{target key} records the meaning of a target so that targets can be
compared across data splits. For a target with $k$ syntactically free
variables, the key lists whether the target is true or false under each weak
order type of those $k$ variables (Section~\ref{Constructing Quantified}), with formulas that differ only
by renaming their free variables receiving the same key. We compute the key from
the quantifier-free target. Since the quantified input is equivalent to its
target, the key also describes the meaning of the input. We compare keys only
between targets with the same number of syntactically free variables. Two such
targets with the same key therefore express the same condition up to renaming.
In contrast, a target is never compared with one that has a different number of
free variables, even if the two express the same condition. For example,
$(x < y) \wedge (z = z)$ has three syntactically free variables, but its truth
does not depend on $z$, so it expresses the same condition on $x$ and $y$ as
$x < y$, which has two. Their keys are computed over different sets of weak
order types and are not compared.

\begin{table}[H]
\centering\small
\setlength{\tabcolsep}{4pt}

\caption{Composition of the four splits. A source is one original formula
paired with its target. Each split has the same number of sources in
each of the ten $(Q,A)$ cells. Target keys may recur across splits.
The last column counts targets that are always true or always false.}
\label{tab:diverse-splits}

\input{tables/composition.tex}
\end{table}

The final evaluation set is constructed from 512 fresh quantifier-free roots.
We exclude families connected to the earlier development pool and select
20 formulas from distinct remaining families in each of the ten $(Q,A)$
groups, giving 200 original formulas. The 200 formulas and their two
equivalent alternative presentations are fixed before model evaluation.
This separation concerns construction history and input structure, while allowing target meanings to recur. In fact, 167 of the 200 quantifier-free targets share
a target key with at least one training target. The other 33 have target keys absent from training.

The target composition also differs across evaluation sets. Of the 200
final targets, 84 (42.0\%) are constant, meaning that they are equivalent
to \texttt{True} or \texttt{False} for every assignment. In the training,
validation and development sets, constant targets account for only
9.7--12.3\% of the formulas. The earlier selection favored target keys selected less often
within each cell. The final selection used distinct families
without balancing target keys (\ref{app:diverse-construction}). Final and development accuracy therefore
reflect different mixtures of target types, and this difference should
be considered when interpreting their results.

\subsection{Equivalent presentations}
\label{sec:presentations}

For each development and final source formula we use the original
input and two systematically constructed variants. The first
variant, called \emph{Rename}, consistently renames bound variables while
leaving free-variable names unchanged. When necessary, fresh variable
names are chosen so that the renaming preserves which occurrences are
bound by each quantifier. The transformation also puts the two sides of
each equality in a fixed order according to their variable names. For
example,
\[
\exists z_1\,(x_2=z_1)
\quad\longrightarrow\quad
\exists u\,(u=x_2).
\]
Here, the bound variable $z_1$ is renamed to $u$, and the sides of the
equality are reversed. This additional equality reordering affects
146 of the 200 final sources and 278 of the 380 development sources.
Thus, Rename combines bound-variable renaming with equality reordering.

The second variant, called \emph{Reorder}, reverses the order of the
component formulas in conjunctions and disjunctions. For example,
$(x<y)\land(y<z)$ becomes $(y<z)\land(x<y)$. Since conjunction and
disjunction are commutative, this change preserves the formula's meaning.
Both variants retain the original quantifier-free target, and their
equivalence to that target is checked using the semantic verification
procedures described in Section~\ref{Constructing Quantified}.

The development set therefore contains $380\times3=1{,}140$ inputs,
and the final set contains $200\times3=600$ inputs, counting each
original formula and its two variants. For two development sources,
Reorder leaves the input text unchanged. We retain the separately
recorded responses to these identical inputs as controls for variability
between evaluations of unchanged text. However, these cases are excluded
when measuring correctness changes between distinct input texts,
leaving 378 eligible development sources for that comparison. All
Reorder variants in the final set change the input text.

%% file: tables/composition.tex
\begin{tabular}{lrrrrr}
\toprule
Split & Sources & Families & Per cell & Target keys & Constant \\
\midrule
Training & 1,870 & 434 & 187 & 145 & 230 (12.3\%) \\
Validation & 310 & 71 & 31 & 44 & 30 (9.7\%) \\
Development test & 380 & 88 & 38 & 50 & 41 (10.8\%) \\
Final evaluation & 200 & 200 & 20 & 69 & 84 (42.0\%) \\
\bottomrule
\end{tabular}

%% file: sections/diverse_design.tex
% Integrated manuscript section.
\subsection{Models and training}

We study two language models, Qwen3.6-35B-A3B~\citep{qwen362026} and
NVIDIA Nemotron-3.5-Lightning-30B-A3B-BF16~\citep{nvidia2026nemotron35lightning},
abbreviated as Qwen and Nemotron. For each model we compare two conditions. We use \emph{base} to mean the released checkpoint before our QE-specific
fine-tuning. This is our zero-shot baseline. It receives the task instruction of \ref{app:prompt} and no worked examples. The \emph{fine-tuned}
condition uses the same checkpoint with a small trained adapter, described
below. Both conditions use the same prompt format and decoding settings.

Each model is trained on the 1{,}870 source pairs of the training split
(Table~\ref{tab:diverse-splits}). A pair consists of a quantified input formula and its verified
quantifier-free target. Only the original formulas are used for training. The
Rename and Reorder presentations of Section~\ref{sec:presentations}
appear only in development and final evaluation. Because each structural family
is assigned to a single split in the development graph (Section~\ref{Separating structural}), no
training formula shares a family with a validation or development formula, and
the final evaluation excludes families connected to the earlier pool.

We fine-tune with low-rank adaptation (LoRA)~\citep{hu2022lora}. The released
weights stay frozen, and only a small set of added parameters, the adapter,
is trained. The adapter covers the attention, MLP and unembedding components and
has rank~16. Training minimizes cross-entropy loss on the tokens of the
reference answer. The model receives the instruction and the quantified formula
and is trained to produce the target formula token by token. Prompt tokens have
weight zero and answer tokens, including the end-of-turn token, have weight one,
so the model is not trained to reproduce the question.
We use the Adam optimizer with a fixed learning rate of $5\times10^{-5}$,
batches of 20 examples and two epochs, where one epoch is one pass over all
1{,}870 training pairs in shuffled order. Because the final batch of each epoch
contains ten examples, a run performs 188 parameter updates. The remaining
optimizer settings and software versions are given in \ref{app:training-implementation}.

Training is partly random, for example in the order of the examples. For each model
we therefore train three adapters on the same 1{,}870 pairs, using three fixed
seeds (2026091801, 2026091802 and 2026091803). This yields three fine-tuned runs per
model. Unless we report results by seed, we average over these three runs. Two Qwen runs were
interrupted and restarted with the same configuration and seeds. These replacements
are not additional experimental seeds (\ref{app:training-implementation}).
The base model is evaluated once per input, since it involves no training.

A checkpoint is a saved state of the adapter. We save one after each of the two
epochs and choose between them using only the 310 validation originals.
For each model and each epoch, we compute the mean accuracy over all three seeds
and over the ten equally weighted complexity cells defined by $(Q,A)$.
The epoch with the higher mean is selected, with ties resolved in favor of the
earlier epoch. For Qwen, the two accuracies are 60.75\% and 59.57\%, so we select
epoch~1. For Nemotron, they are 53.33\% and 55.81\%, so we select epoch~2.
The selection is made once per model, not per seed, and all three seeds at
the selected epoch enter the reported comparison. Because the validation cells
have equal size, the mean over cells equals the accuracy over all validation
originals. Development and final outputs play no role in this choice.

All conditions, base and fine-tuned, use the same task instruction, followed by the
formula, as specified in \ref{app:prompt}. The prompt is rendered through the corresponding model's chat template
with thinking disabled, so each model answers directly without a separate reasoning trace.
Decoding uses temperature zero and a limit of 256 output tokens. Truncated
responses are counted as failures (Section~\ref{scoring responses}). Temperature
zero is intended to make decoding deterministic, but Section~\ref{Identical inputs} reports that identical inputs can
still produce different saved responses. Accuracy for each seed is reported in
Table~\ref{tab:diverse-seeds}, and the categories of output errors in Table~\ref{tab:diverse-quality}.

\subsection{Scoring responses}
\label{scoring responses}

We score each response in two stages. First, the response must satisfy the
output requirements of \ref{app:prompt}. The parser must consume the entire response and find a quantifier-free formula that uses only free variables of the input, $<$, $=$,
negation, conjunction, disjunction, implication, parentheses and the constants
\texttt{True} and \texttt{False}. The check is applied to the response exactly
as written, before any simplification, so a quantifier that simplification
could remove still violates the requirements. Second, a nontruncated response
that satisfies the output requirements is correct if both semantic procedures
of Section~\ref{Constructing Quantified} verify its equivalence to the fixed target. The response need not match
the reference formula symbol for symbol. Parse failures,
violations of the output requirements and truncated responses count as failures
and remain in the denominator, so accuracy is computed over all outputs. Z3
runs with a two-second timeout. If a semantic check is unresolved, or if the
two checkers disagree, evaluation pauses and the raw response is preserved
instead of being scored as incorrect. No such cases remain among the saved
responses (\ref{app:diverse-details}). Because both procedures share the same input parser,
their agreement does not independently validate the parsing
(\ref{app:prompt}).

\subsection{Primary comparison and additional analyses}
\label{Primary comparison}

The primary outcome is the fine-tuning gain in accuracy on the original formulas
of the final evaluation set, computed separately for each model. We average
accuracy with equal weight over the ten $(Q,A)$ complexity cells and over the
three trained seeds, and subtract the accuracy of the base model. For example,
Qwen's fine-tuned accuracy of 59.83\% minus its base accuracy of 24.00\% gives a
gain of 35.83 percentage points (Table~\ref{tab:diverse-primary}). Development results are reported
separately. The paired comparisons of Section~\ref{sec:paired} between original and renamed
or reordered formulas complement this outcome by describing which answers are
lost or gained across equivalent presentations.

To quantify uncertainty, we use a bootstrap that resamples whole structural
families (Section~\ref{Separating structural}) rather than individual formulas. Each resampled family
carries all of its source formulas together with every condition, presentation
and trained seed. The base model's response is recorded once per input and is
not counted as three independent observations. We use 20{,}000 resamples and
report percentile 95\% intervals. These intervals are conditional on the three
observed training runs and the saved responses. They do not include the
variation that repeating the training or the inference would introduce. Because
there are two primary gains, \ref{app:diverse-details} also reports 97.5\% intervals as a
multiplicity sensitivity check. Both remain positive.

Before collecting any model outputs, we fixed the primary comparison, the data
splits, the checkpoint-selection rule, the training settings and the
family-level resampling. We chose the number of resamples after collecting the outputs.
We also examined subgroups defined by quantifier count, alternation,
connectives and properties of the target, and checked two simple
substitution rules. We subsequently checked whether changing the quantifier
symbols could change each formula's meaning. These analyses are exploratory. We report
pointwise intervals and do not test subgroup differences for significance.
Because alternation varies together with
formula size, nesting and target complexity, we interpret its association with
accuracy descriptively, not causally.

%% file: sections/diverse_results.tex
\section{Results}
\label{sec:diverse-results}

\subsection{Fine-tuning improves verified accuracy}

Both models correctly solve more of the 200 original final-set problems
after fine-tuning (Table~\ref{tab:diverse-primary}). An answer is counted as correct only if it
satisfies the output requirements and is equivalent to the input formula.
Nemotron's accuracy increases from 24.50\% to 57.67\%, a gain of 33.17
percentage points, while Qwen's increases from 24.00\% to 59.83\%, a gain
of 35.83 points. The primary measure averages the three trained runs and
weights the ten $(Q,A)$ complexity cells equally. Since each cell contains
the same number of formulas, this also gives the overall accuracy across
the 200 original formulas.

\begin{table}[H]
\centering\small
\caption{Verified accuracy on the 200 final original formulas (\%). Base is
the released model before fine-tuning. Fine-tuned is the mean over the three
trained runs. Gain is Fine-tuned minus Base, in percentage points (pp). The
95\% intervals come from the family bootstrap of Section~\ref{Primary comparison} and are
conditional on the three recorded training runs.}
\label{tab:diverse-primary}
\input{tables/primary.tex}
\end{table}

All 254 errors made by fine-tuned Nemotron across the three runs
are well-formed answers with the wrong meaning. Of Qwen's
241 errors, 240 are of this kind and one is a format error
(Table~\ref{tab:diverse-quality}).
Could the gains reflect only better compliance with the response
format? Even if we credited every invalid or truncated base response
as correct, the gains would still be 24.17 points for Nemotron and
35.33 points for Qwen.

All three trained runs improve on their respective base condition. After
fine-tuning, Qwen's estimated accuracy is 2.17 percentage points higher
than Nemotron's, but the 95\% confidence interval for this difference,
$[-3.11,\,7.44]$, includes zero. We therefore cannot establish a clear difference between models. On the separate development set, Nemotron improves from 11.05\% to
40.44\%, and Qwen from 8.42\% to 54.21\%. These results are reported
separately from the final evaluation. The accuracy for each training run
is given in Table~\ref{tab:diverse-seeds}.

\subsection{Gains extend to nonconstant answers}

The composition of the final evaluation set helps explain the overall
accuracy results. A constant target is a quantifier-free formula
equivalent to \texttt{True} or \texttt{False}, regardless of the values
of its free variables. For example, $x=x$ is always true, whereas
$x<x$ is always false in a strict linear order. There are 84 constant
targets among the 200 final formulas, compared with 41 among the 380
development formulas. Consequently, always returning \texttt{True}
would achieve 28\% accuracy on the final set, while always returning
\texttt{False} would achieve 14\%. It is therefore useful to examine
the nonconstant targets separately, since their correct answers
express conditions that depend on the variables.

On the 116 nonconstant targets, both fine-tuned models achieve
48.56\% accuracy, compared with 5.17\% for base Nemotron and 0.86\%
for base Qwen (Table~\ref{tab:diverse-subgroups}). Each fine-tuned
model gives 169 correct answers in $3\times116=348$ attempts.
One change is that the models return a smaller proportion of constant answers on these
problems. Before fine-tuning, 81 of Qwen's 116 responses and 66 of
Nemotron's express a constant truth value. After fine-tuning the counts
are 80 and 64, respectively, out of 348 responses per model. We classify
answers by their meaning, so $x=x$ counts as a constant answer.

In 36 of these 116 problems, a correct answer already occurs in the
input as a quantifier-free subformula. We call the remaining 80
problems the \emph{no-copy} cases. On these, Nemotron improves from
3.75\% to 45.83\% and Qwen from 0\% to 46.67\%. These subsets were
examined after the main experiment.

\begin{table}[H]
\centering\small
\setlength{\tabcolsep}{4pt}
\caption{Accuracy on final-set subgroups (\%). The 80 no-copy cases
are a subset of the 116 nonconstant cases. Gain is the mean tuned accuracy
minus base accuracy in percentage points. Intervals are pointwise and exploratory.}
\label{tab:diverse-subgroups}
\input{tables/subgroups.tex}
\end{table}

In 29 of the 80 no-copy cases, every quantified subformula has a
constant truth value
(\ref{app:no-copy-diagnostic}). Although the bound variables occur in their respective
quantifier bodies, this does not guarantee that the quantified
subformulas express conditions whose truth depends on their free
variables. We therefore examine the remaining 51 cases, in which at
least one quantified subformula has a nonconstant truth value. On this
more restrictive subset, accuracy increases from 3.92\% to 41.83\% for
Nemotron and from 0\% to 45.75\% for Qwen (Table~\ref{tab:diverse-stricter}). The improvement persists even under this additional restriction.

\begin{table}[H]
\centering\small
\caption{Accuracy (\%) on the 51 no-copy cases with at least one
nonconstant quantified subformula. Gains in percentage points and
exploratory intervals are calculated as in Table~\ref{tab:diverse-subgroups}.}
\label{tab:diverse-stricter}
\input{tables/stricter.tex}
\end{table}

\Needspace{13\baselineskip}
\subsection{How far does simple substitution go?}
\label{sec:substitution}

Consider the following rule. Take the free variable with the smallest
index in the input, replace every bound occurrence by that variable
and delete all quantifiers. The rule treats $\exists$ and $\forall$
in exactly the same way. It fails on the example in the introduction.
For an example where it works, consider the following final input.
We write $z$ for $z_1$.
\begin{equation}
 \neg\bigl((x_2<x_1)\land
 \exists z\,((x_2=z)\to((z=z)\land(x_2=z)))\bigr).
 \label{eq:both-directions}
\end{equation}
The implication is true for every $z$. Substituting $x_1$ for $z$
therefore gives a formula equivalent to the correct answer,
$\neg(x_2<x_1)$.

We applied the rule to the original inputs after the experiment, using
no training examples or reference answers to construct its outputs.
All 200 outputs fit within the 256-token limit for both models.
Under the same scoring procedure the rule solves 147 problems
(73.5\%), more than either fine-tuned model on average. This includes
71 of the 116 nonconstant cases and 29 of the 51 cases in
Table~\ref{tab:diverse-stricter}. Excluding constants and direct
copies still leaves many problems that can be solved without
distinguishing the two quantifiers.

What happens on the 53 problems the rule gets wrong? Nemotron solves
4 of 53 before training and 62 of 159 across the three fine-tuned runs
(7.5\% and 39.0\%). Qwen goes from 5 of 53 to 64 of 159
(9.4\% and 40.3\%). Both models therefore improve even on problems where this rule fails.
We cannot infer which procedure the models use. \ref{app:substitution}
gives a second check using all the free variables.

\paragraph{When the choice of quantifier matters}
For a formula with $Q$ quantifiers, we kept the variables, their scopes
and all other symbols fixed and tried all $2^Q$ assignments of $\exists$
and $\forall$ to the quantifier positions. We compared each resulting
formula with the original target. This is a check on the problems.
We did not query the models on these new inputs.

For 113 of the 200 formulas, all assignments give the same meaning.
For example, in~\eqref{eq:both-directions} the implication holds for
every $z$, so changing $\exists$ to $\forall$ leaves the answer unchanged.
The substitution rule necessarily works on all 113 formulas
(\ref{app:choice}). In the other 87, at least one assignment
changes the meaning. This group is defined without using the success
or failure of the rule or of either model.

On these 87 originals, Qwen improves from $6/87$ (6.9\%) to $115/261$
(44.1\%) and Nemotron from $5/87$ (5.7\%) to $110/261$ (42.1\%).
The substitution rule solves $34/87$ (39.1\%). Relative to this rule,
Qwen gains 4.98 points and Nemotron 3.07 points. The exploratory
95\% paired intervals, $[-7.53,17.22]$ and $[-9.40,15.36]$ points,
respectively, include zero. On these problems we see clear gains over
each model's starting checkpoint, but the comparison with the rule is
less precise.

\subsection{Small accuracy differences conceal frequent correctness changes}

On the reordered inputs both fine-tuned models give exactly 13 fewer
correct answers out of 600. For Nemotron, 107 answers are correct only
on the original and 94 only on the reordered input. For Qwen, the
corresponding counts are 87 and 74. The difference is 13 in both
cases, but the sums are 201 and 161. Thus the same net decrease of
2.17 percentage points accompanies a change in correctness in
33.50\% of Nemotron's pairs and 26.83\% of Qwen's
(Table~\ref{tab:diverse-transitions}).

The 95\% intervals for the accuracy change are $[-8.00, 3.50]$ and
$[-7.33, 3.17]$ percentage points, respectively. Both include zero.
The corresponding intervals for the correctness-change rate are
$[29.16, 38.00]\%$ and $[22.50, 31.33]\%$. Rename, which combines
renaming bound variables with reordering equalities, gives smaller
accuracy changes ($-0.50$ and $-0.67$ points) and changes in
correctness in 20.50\% and 16.00\% of pairs. These comparisons
describe recorded responses. Section~\ref{Identical inputs} explains
why they cannot isolate the effect of rewriting.

\begin{table}[H]
\centering\small
\setlength{\tabcolsep}{4pt}
\caption{Paired outcomes of the fine-tuned models on the final set (\%). Each
row pools 200 pairs per run across three runs. Lost and Gained give the percentages of
pairs correct only on the original or only on the variant, respectively.
Changed is their sum. Net is Gained minus Lost in percentage points.
Calculations use unrounded values.}
\label{tab:diverse-transitions}
\input{tables/transitions.tex}
\end{table}

The answers to formula~\eqref{eq:both-directions} illustrate both
directions of change. In its first fine-tuned run, Nemotron gives
$\neg((x_2<x_1)\land(x_2=x_2))$ on the original, which is correct.
On the reordered input it gives $\neg((x_2<x_2)\to(x_2<x_1))$,
which is always false. Qwen, in its second run, goes the other way.
It gives $\neg((x_2<x_1)\land(x_2<x_2))$, which is always true,
and then $\neg(\neg(x_2<x_2)\land(x_2<x_1))$, which is correct.

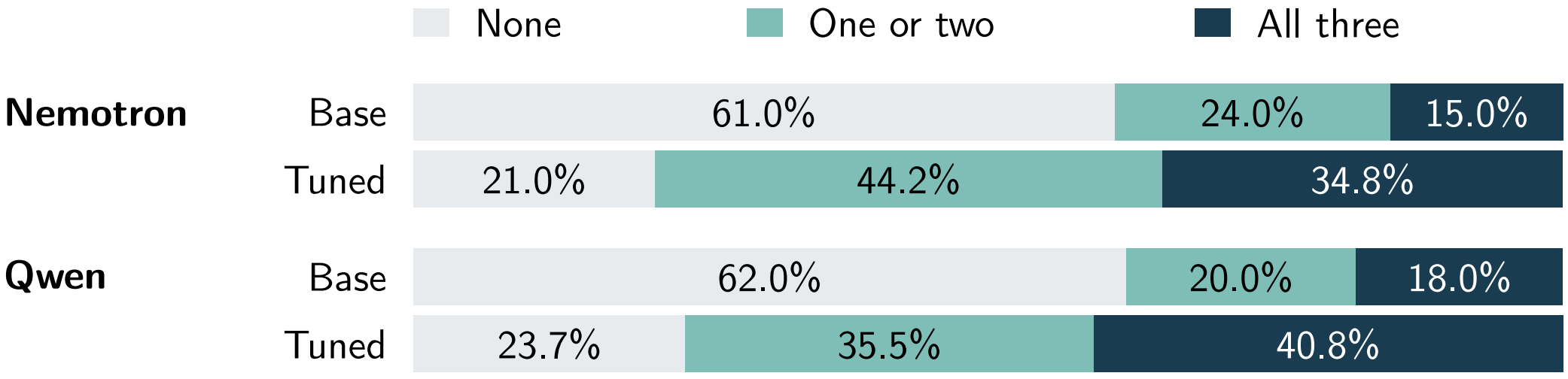
\begin{figure}[htbp]
\centering
\input{figures/presentations.tex}
\caption{How many presentations of the same formula are answered
correctly? Each row covers 200 formulas. For the fine-tuned models we
count each formula once per run, giving 600 groups of three responses.
The middle segment counts cases in which the model is correct on some presentations and wrong on others.}
\label{fig:three}
\end{figure}

For each run, we now ask on what fraction of the 200 formulas
all three responses are correct. We call the mean of these fractions
\emph{all-presentations accuracy}. It is 34.83\% for Nemotron (95\% interval $[29.40, 40.45]\%$)
and 40.83\% for Qwen ($[34.76, 47.09]\%$), compared with 57.67\% and 59.83\%
on the originals alone. Before fine-tuning, the corresponding all-presentations
accuracies were 15.00\% and 18.00\%. Figure~\ref{fig:three} shows
how often the models answer none, some or all of the presentations
correctly. A wrong answer on all three need not be the same wrong
answer each time.

A higher correctness-change rate after training does not by itself indicate
lower reliability, because training also changes how many original answers are
correct and can therefore be lost. Before training, Nemotron answers only
24.50\% of the original formulas correctly, so few answers are available to
lose. After training it answers 57.67\% correctly. To account for this, we also
report the conditional loss, the fraction of originally correct answers that
become incorrect under a variant. For Nemotron under Reorder, the
correctness-change rate rises from 16.5\% before training to 33.5\% after,
while the conditional loss is 32.65\% before and 30.92\% after. The 95\%
intervals for the conditional loss, $[20.00, 46.34]\%$ and $[24.86, 37.25]\%$,
describe each rate separately. Table~\ref{tab:diverse-reliability} reports both measures before and after training.

Correctness can also conceal a change from one wrong meaning to another.
Restricting attention to Original--Reorder pairs with two valid responses,
Qwen gives inequivalent answers in 259 of 595 pairs and Nemotron in
293 of 599. In 101 and 92 of those pairs, respectively, both answers
are wrong. We compared the two responses directly over all weak order
types of the input's free variables.

\subsection{Identical inputs can also produce different answers}
\label{Identical inputs}

The development test contains 380 source formulas (Table~\ref{tab:diverse-splits}).
For two of them, the \emph{Reorder} transformation leaves the input text
unchanged, because the formula contains no conjunction or disjunction whose
conditions could be swapped. We write one of them below, using $z$ for $z_1$.
\[
\bigl((\exists z\,(z<x_3))\to(x_2=x_3)\bigr)\to(x_1=x_3).
\]
For these two sources, the
original and Reorder prompts are therefore character-for-character identical.
We keep them as \emph{identical-input controls} and analyze them
separately from the comparisons in which the text changes.

Across the two sources and both models, we have 16 pairs of
responses (one base and three trained pairs per model and source).
Correctness differs in two pairs, both for the formula above. In the first fine-tuned Qwen
run, the response to the original input is incorrect, while the separately
recorded response to the identical Reorder input is correct. In the third run,
the reverse occurs. For base Nemotron, the two recorded responses to this
formula are semantically different from each other, but both are incorrect, so
their correctness does not differ. For the second formula, the two recorded
responses coincide for every model and training condition.

We examine the third Qwen run in more detail. In DLO, every element has a
smaller element, so $\exists z\,(z<x_3)$ is always true, and the correct
quantifier-free answer is
\[
(x_2=x_3)\to(x_1=x_3).
\]
Qwen gives this correct answer for one of the two identical inputs. For the
other, it gives the incorrect answer
\[
(x_2<x_3)\to(x_1=x_3).
\]
These formulas are not equivalent. Take $x_1=0$ and $x_2=x_3=1$. The correct
answer is false, because $x_2=x_3$ is true while $x_1=x_3$ is false. The
incorrect answer is true, because its antecedent $x_2<x_3$ is false.

The input text, prompt tokens and reference answer are identical in the two
evaluations, and both outputs end normally. The semantic checks confirm that
the recorded responses differ in correctness under nominally identical input
conditions at temperature zero. However, the records do not establish the
technical cause of this variation. Since only two sources provide
identical-input controls, these results cannot determine how often such
variation occurs more generally, or how much it contributes to the differences
observed between rewritten inputs.

\subsection{Alternation and connective profiles give exploratory detail}

Alternation $A$ is the maximum number of switches between existential and universal
quantifiers along any path in negation normal form (Section~\ref{Measuring formula}). One might expect
accuracy to fall as $A$ grows, but the results do not show this consistently
(Table~\ref{tab:diverse-cells}). For $Q=3$ quantifiers, Qwen's accuracy decreases across the three
alternation levels, whereas Nemotron's does not. For $Q=4$, neither model
follows that pattern.

We also compared formulas with no alternation ($A=0$) to formulas with the
maximum possible alternation for their number of quantifiers ($A=Q-1$). This
comparison is made separately for each value of $Q$, so both groups always
contain formulas with the same number of quantifiers. For example, for $Q=3$ we
compare formulas with $A=0$ to formulas with $A=2$, and we never compare
formulas with different values of $Q$. Keeping $Q$ fixed matters because a
formula needs more quantifiers to allow more alternation. If $Q$ were allowed
to vary, a difference in accuracy could reflect the number of quantifiers alone. The comparison is possible only for
$Q=2,3,4$, since for $Q=1$ the only possible value is $A=0$.

Formulas with more alternation tend to be larger and to have larger targets. We therefore also compared formulas with similar values of these properties. Within each $Q$,
we grouped formulas by their size (number of syntax-tree nodes, in bins of
width five), their number of free variables and the size of their target (in
bins of width three), and kept only the groups that contain formulas of both
types (\ref{Quantifier-count and alternation cells}). This leaves very few formulas. Of the 20 formulas available
for each alternation level, only 8 and 8 remain for $Q=2$, 8 and 8 for $Q=3$,
and 5 and 4 for $Q=4$, that is, 16, 16 and 9 formulas in total. With so little
overlap, the comparison depends strongly on which formulas remain, so we treat
it as a descriptive check.

We also examined how accuracy varies with the connectives in the input
formula. The connectives are negation, conjunction, disjunction and
implication. Among the 200 final formulas, 158 use all four connective types,
41 use three and one uses two. Only 14 formulas contain no implication, so
most formulas contain at least one.

The tables in \ref{Connective profiles} report accuracy by the total number of connectives, by the
number of distinct connective types and by the number of implications, each
with its sample size. Many categories contain very few formulas. These tables
do not allow us to rank formulas by difficulty according
to connective variety or any other connective property.

%% file: tables/primary.tex
\begin{tabular}{lrrrr}
\toprule
Model & Base & Fine-tuned & Gain (pp) & 95\% CI for gain \\
\midrule
Nemotron & 24.50 & 57.67 & +33.17 & [26.23, 40.10] \\
Qwen & 24.00 & 59.83 & +35.83 & [29.21, 42.33] \\
\bottomrule
\end{tabular}

%% file: tables/subgroups.tex
\begin{tabular}{lrlrrrr}
\toprule
Target group & $n$ & Model & Base & Tuned & Gain & 95\% CI \\
\midrule
Constant & 84 & Nemotron & 51.19 & 70.24 & +19.05 & [8.05, 30.04] \\
Constant & 84 & Qwen & 55.95 & 75.40 & +19.44 & [7.88, 30.92] \\
Nonconstant & 116 & Nemotron & 5.17 & 48.56 & +43.39 & [35.19, 51.52] \\
Nonconstant & 116 & Qwen & 0.86 & 48.56 & +47.70 & [40.12, 55.17] \\
Nonconstant, no copy & 80 & Nemotron & 3.75 & 45.83 & +42.08 & [32.50, 51.64] \\
Nonconstant, no copy & 80 & Qwen & 0.00 & 46.67 & +46.67 & [37.44, 55.86] \\
\bottomrule
\end{tabular}

%% file: tables/stricter.tex
\begin{tabular}{lrrrrl}
\toprule
Model & $n$ & Base & Tuned & Gain & 95\% CI \\
\midrule
Nemotron & 51 & 3.92 & 41.83 & 37.91 & [26.19, 49.41] \\
Qwen & 51 & 0.00 & 45.75 & 45.75 & [34.00, 57.47] \\
\bottomrule
\end{tabular}

%% file: tables/transitions.tex
\begin{tabular}{llrrrrrr}
\toprule
Change & Model & Both & Lost & Gained & Neither & Changed & Net \\
\midrule
Rename & Nemotron & 47.17 & 10.50 & 10.00 & 32.33 & 20.50 & -0.50 \\
Rename & Qwen & 51.50 & 8.33 & 7.67 & 32.50 & 16.00 & -0.67 \\
Reorder & Nemotron & 39.83 & 17.83 & 15.67 & 26.67 & 33.50 & -2.17 \\
Reorder & Qwen & 45.33 & 14.50 & 12.33 & 27.83 & 26.83 & -2.17 \\
\bottomrule
\end{tabular}

%% file: figures/presentations.tex
% Proportions of source-run triples with 0, 1 or 2, and 3 correct responses.
\begin{tikzpicture}[x=.101cm,y=1cm,font=\sffamily\small]
  \foreach \start/\colorname/\lab in {0/nonecorrect/None,29/mixed/One or two,68/ink/All three}{
    \fill[\colorname] (\start,0.66) rectangle ++(3.1,.25);
    \node[anchor=west] at (\start+4,.785) {\lab};
  }
  \foreach \y/\model/\state/\a/\b/\n/\p/\q/\r in {
   0/Nemotron/Base/122/48/200/61.0/24.0/15.0,
   -.59/{}/Tuned/126/265/600/21.0/44.2/34.8,
   -1.45/Qwen/Base/124/40/200/62.0/20.0/18.0,
   -2.04/{}/Tuned/142/213/600/23.7/35.5/40.8}{
   \pgfmathsetmacro{\u}{\a/\n*100}
   \pgfmathsetmacro{\v}{(\a+\b)/\n*100}
   \node[anchor=west,font=\sffamily\small\bfseries] at (-37,\y) {\model};
   \node[anchor=east] at (-1.0,\y) {\state};
   \fill[nonecorrect] (0,\y-.25) rectangle (\u,\y+.25);
   \fill[mixed] (\u,\y-.25) rectangle (\v,\y+.25);
   \fill[ink] (\v,\y-.25) rectangle (100,\y+.25);
   \node at ({\u/2},\y) {\p\%};
   \node at ({(\u+\v)/2},\y) {\q\%};
   \node[white] at ({(\v+100)/2},\y) {\r\%};
  }
\end{tikzpicture}

%% file: sections/diverse_discussion.tex
\section{Discussion}
\label{sec:diverse-discussion}

Fine-tuning improves verified quantifier elimination on formulas from
structural families held out from training (Table~\ref{tab:diverse-primary}). The gains extend to
formulas with nonconstant targets. They also persist on the 80 formulas with no equivalent quantifier-free subformula
to copy, and on the 51 of these that also contain at least one
quantified subformula with a nonconstant truth value (Tables~\ref{tab:diverse-subgroups} and \ref{tab:diverse-stricter}). Paired
evaluation shows which correct answers are lost or gained across equivalent
presentations of the same formula. These changes largely offset each other in
average accuracy (Table~\ref{tab:diverse-transitions}).

There is a limit to what these gains tell us. Even among the
51 formulas in Table~\ref{tab:diverse-stricter}, substituting a single free variable
for every bound variable gives 29 correct answers. Conversely, on
the 53 formulas in the full set where this rule fails, both models
improve after fine-tuning.
The 87 problems whose meaning can change with the quantifiers include
34 successes and 53 failures of the rule. Here the
rule and the models often solve different problems. Across the three runs,
Qwen gets 64 cases right where the rule fails and misses 51 where it succeeds.
For Nemotron the counts are 62 and 54. These are counts of source--run pairs.

The identical-input controls (Section~\ref{Identical inputs}) show that correctness can also
differ when the input text is exactly the same. With only two such sources, we cannot
estimate how often repeated evaluations would differ on the final set
or how much of the observed change is due to rewriting.

The results describe transfer to new structural families within a shared
grammar and library of equivalences
(\ref{app:diverse-construction}). The benchmark contains formulas with at most four quantifiers and
at most four free variables, and the separation into families relies on the structural
criterion described in Section~\ref{Separating structural}. Of the 200 final targets, 167 share a
target key with at least one training target and 33 do not. On those 33 problems the fine-tuned models reach
42.42\% for Nemotron and 45.45\% for Qwen (\ref{app:unseen}).
In addition, 42.0\% of the final targets are constant, compared with
9.7--12.3\% in the training, validation and development splits (Table~\ref{tab:diverse-splits}), so
accuracy on the final and development sets reflects different mixtures of
target types. The subgroup analyses show gains under specific filters, but they
do not show whether the models learned a general quantifier elimination
procedure. Finally, the number of quantifiers and the alternation describe the
syntax of a formula, and the small overlap between some complexity groups
limits what can be said about their relative difficulty.

These findings concern the setting we tested. Both the base and the fine-tuned
models received the same task instruction with no worked examples, used chat
templates with thinking disabled, and were limited to 256 output tokens.
The prompt did not state the parser's scope conventions explicitly.
The gains could include learning the notation and the form of a
typical target. Comparing with a few worked examples or an adapter
trained on a separate syntax task would help separate these
effects. The
Rename variant combines two changes, renaming bound variables and ordering the
sides of equalities, so our results do not isolate the effect of each one. The
confidence intervals describe variation across structural families, given the
three training runs and the saved responses. They do not cover new training
runs, repeated inference, other formula distributions, other libraries of
equivalences or other prompts.

\Needspace{18\baselineskip}
\section{Conclusion}

We fine-tuned two language models, Qwen and Nemotron, for quantifier
elimination in dense linear orders without endpoints. On formulas from
held-out structural families, fine-tuning increased verified accuracy over the
base models by 35.8 percentage points for Qwen and by 33.2 points for
Nemotron, and the improvement extends to formulas with nonconstant targets.
Yet even a rule that ignores the distinction between $\exists$
and $\forall$ solves 147 of the 200 problems. On the remaining 53, accuracy rises from
9.4\% to 40.3\% for Qwen and from 7.5\% to 39.0\% for Nemotron. On the broader set of 87 formulas whose
meaning depends on the choice of quantifiers, neither model has a
clear advantage over the rule.

Comparing answers to equivalent presentations of the same formula shows
something that average accuracy hides. With reordered conjunctions and
disjunctions, each model gives just 13 fewer correct answers in 600
comparisons. Yet correctness changes in 161 pairs for Qwen and
201 for Nemotron. Even with identical inputs we observed a correct answer on one occasion
and an incorrect one on another. We therefore cannot say how much of
this variation is due to reordering. The models improved on new
families within a shared grammar. Whether they learned a general
quantifier elimination procedure remains open. A direct test would
present both members of a pair that differ only in one quantifier and
require different answers, alongside equivalent rewrites and repeated
identical inputs.

%% file: sections/diverse_technical_details.tex
% Integrated manuscript appendix.
\section{Construction and structural separation}
\label{app:diverse-construction}
We constructed a set $F$ of 1,024 quantifier-free formulas. From these, we built a collection $T$ of 8,722 quantified candidates, each equivalent to a formula in $F$, with the aid of an auxiliary library $L$ of 2,027 pairs $(f_i,q_i)$. In each pair, $f_i$ is a quantifier-free formula and $q_i$ is an equivalent quantified formula. Equivalence throughout this construction is understood in the theory of dense linear orders without endpoints (DLO).

Each formula in $F$ has two to four syntactically free variables. We sampled roots from the Boolean grammar with at most three levels of connectives, discarding duplicate structures and formulas with fewer than two free variables. The library was generated separately, and its quantified formulas have at most two quantifiers and at most four free variables. We grouped library formulas when they had the same number of free variables and the same meaning, possibly after renaming those variables.

Starting from a formula in $F$, we constructed quantified formulas through successive substitutions. At each step, we selected a subformula and replaced it with an equivalent quantified formula from the library, matching its free variables and renaming bound variables when needed to avoid capture. Each accepted substitution added exactly one quantifier while preserving the meaning of the whole formula.

For example, consider the formula
\[
(x<y)\lor(x=y).
\]
In DLO, $x<y$ is equivalent to $\exists z\,(x<z\land z<y)$. Replacing the first subformula therefore gives
\[
\bigl(\exists z\,(x<z\land z<y)\bigr)\lor(x=y),
\]
which has the same meaning as the original formula. Further substitutions can introduce additional quantifiers.

To find suitable replacements, we compared formulas by their truth values for every possible ordering and equality pattern of their free variables. For example, for $x$ and $y$, these patterns are $x<y$, $x=y$, and $y<x$. We call each such pattern a \emph{weak order type}. Matching truth values across all weak order types establishes equivalence in DLO for the formulas considered here.

For each accepted substitution, a recursive procedure compared truth values over weak order types, and Z3 checked whether the formulas could disagree over the real numbers with order and equality. We checked both the substituted subformula and the resulting whole formula against their respective originals.

For each formula in $F$, we attempted two sequences of substitutions. A sequence could reach at most four quantifiers, and each step allowed up to twelve attempts to find an acceptable replacement. We allowed at most 80 syntax-tree nodes and depth 20 for a candidate. The order-type checker allowed up to 250,000 recursive evaluations per truth table, and Z3 had a two-second timeout per check. Candidates containing a vacuous quantifier---one whose bound variable does not occur free in its body---were retained separately and did not advance the construction.

These sequences produced 8,175 eligible candidates. We then generated 547 additional candidates to improve coverage of combinations of quantifier count and alternation that were poorly represented. Together, these form the collection $T$ of 8,722 candidates. Candidates record construction steps, so different candidates can have the same structure.

We selected 2,560 candidates from $T$ for the development dataset. To obtain a balanced selection, we considered the number of quantifiers $Q$ and the maximum number of alternations $A$ along a path after conversion to negation normal form. The possible combinations with one to four quantifiers give ten groups, and we selected 256 candidates from each group.
We first retained one candidate per distinct normalized structure,
leaving 8,598 candidates. Within each group we repeatedly selected
a target key with the fewest selections so far, breaking ties by its
use across groups and then by a fixed hash. Within that key we favored
less used roots and syntactic profiles. Constant targets accounted for
3,503 of the 8,598 candidates and 301 of the selected 2,560.

Before dividing these candidates into training, validation and development-test sets, we grouped structurally related formulas into families. A family can contain formulas derived from the same root, as well as formulas linked by identical or near-duplicate structures. We considered the full candidate pool when forming these groups, because an unselected candidate can connect two selected formulas. Each family was then assigned to a single split.

For the final evaluation set, we started from 512 fresh quantifier-free roots and used the same library. We excluded families connected to the earlier development pool, then selected 20 formulas from each of the ten $(Q,A)$ groups, with at most one formula from each family. We considered the groups with the fewest eligible families first. Within each group, a fixed hash ordering of candidate identifiers determined the order of selection, skipping families already used. This produced 200 final evaluation formulas.
There was no preference for less frequent target keys at this stage.
Among the 4,211 fresh candidates, 3,165 remained eligible after excluding
connections to the earlier pool. Of these, 1,397 had constant targets.

The original graph fixed the training, validation and development splits.
The enlarged graph determined eligibility for the final set. New candidates
can also link previously separate components. In the enlarged graph one component links training to ten validation
sources, and three others link training to six development-test sources in total. None contains a selected final source. As a sensitivity
check, we excluded the 10 validation sources and recomputed the ten-cell
means over the remaining 300. Qwen still selects epoch~1 (61.13\% versus
60.41\%) and Nemotron epoch~2 (55.83\% versus 54.12\% for epoch~1).
All reported main analyses retain the original splits.

\Needspace{19\baselineskip}
\section{Frozen model instruction and response syntax}
\label{app:prompt}
Every condition receives the following instruction, with the same words
and punctuation. Line breaks here are for display.
\begin{quote}\small\ttfamily\raggedright
Eliminate all quantifiers from the input formula in the theory of dense
linear orders without endpoints (DLO), with only \textless{} and = as relations.
E means exists and A means for all. Return exactly one equivalent
quantifier-free formula, using only free variables of the input, \textless{}, =,
\texttt{\textasciitilde}, \texttt{\&}, \texttt{|}, -\textgreater{},
parentheses, and the constants True and False.
Return only the formula: no explanation, proof, code fence, or label.
\end{quote}
The instruction is followed by a blank line, \texttt{Formula: } and the
input formula, then a newline and \texttt{Answer:}. The model-specific
chat template has thinking disabled. No worked examples are appended.
The model receives one user message with a generation prompt.
The decoding request specifies one sample, temperature zero, up to
256 tokens and the end-of-turn token as the stop token. The client
submits up to eight requests before retrieving the results. This does
not establish how the provider batched them. Before parsing, the
client removes a final end-of-turn token if present, decodes the
remaining tokens and strips surrounding whitespace.

The parser must consume the full response. Quantifiers and negation
bind to the next unary expression. Parentheses delimit a larger body.
Conjunction binds more tightly than disjunction, which binds more
tightly than right-associative implication. The scorer preserves the
parsed syntax. A quantified subexpression fails the output contract
even if simplification would remove it. It allows implication, Boolean
constants and any equivalent expression satisfying the contract.

For contract-valid, nontruncated outputs, the order-type procedure and
Z3 each compare the response with the certified target. Z3 has a
two-second verification timeout. Either an unresolved check or a
disagreement triggers a pause and preserves the raw response. The two
procedures use different semantic checks but share the input parser.
Their agreement therefore does not independently validate parsing.

%% file: sections/order_type_proof.tex
\paragraph{Algorithm}
In the implementation, an environment $e$ assigns exact rational
representatives to variables. A weak order type specifies
their relative order, including ties. Write $V(\theta,e)$ for the truth value
returned by the evaluator for formula $\theta$ under $e$.
If the distinct assigned values are $a_1<\cdots<a_k$ with $k\geq1$, take
\[
\begin{aligned}
 C(e)={}&\{a_1-1,a_k+1\}\cup\{a_i:1\leq i\leq k\}\\
       &{}\cup\{(a_i+a_{i+1})/2:1\leq i<k\}.
\end{aligned}
\]
These exact rational representatives cover each assigned point, each interval
between adjacent points and both outer rays. If $k=0$, take $C(e)=\{0\}$.
The arithmetic chooses representatives for the implementation. It adds
no arithmetic operations to the language of DLO.
Atoms and Boolean connectives are evaluated directly. Quantifiers use
\[
\begin{aligned}
 V(\exists z\,\theta,e)&=\bigvee_{c\in C(e)}V(\theta,e[z\mapsto c]),\\
 V(\forall z\,\theta,e)&=\bigwedge_{c\in C(e)}V(\theta,e[z\mapsto c]).
\end{aligned}
\]
Each branch copies the environment, keeping shadowed bindings local.
Here $e[z\mapsto c]$ assigns $c$ to $z$. If a nested quantifier reuses that
variable name, its assignment replaces the outer one only inside its own scope.
For $n$ free variables, the checker enumerates assignments to consecutive
integer ranks, using every rank from zero to the largest assigned rank.
This gives one representative of each weak order type. With no free
variables, it checks the empty environment once.

\paragraph{Proposition}
For every first-order formula built from order and equality atoms,
Boolean constants and connectives, and existential and universal
quantifiers, $V$ gives its DLO truth value. Two formulas are equivalent exactly
when $V$ agrees on all enumerated assignments to the union of their free
variables. This statement concerns the unrestricted recursive procedure.
The implementation used here limits free-variable enumeration to four
variables and imposes an evaluation budget. Exceeding a resource limit
returns an unresolved check, not a verdict of inequivalence.

\paragraph{Proof}
Induct on the formula, showing that truth depends only on the environment's weak
order type. Atoms depend on order and equality. Boolean operations preserve the claim.
At a quantifier, every value either equals an assigned point or lies in an
interval or outer ray. Density and absence of endpoints make every such cell
nonempty. Values in the same cell induce the same extended order type, so the
induction hypothesis gives the same truth value for the body.
Disjunction over cells handles $\exists$ and conjunction handles $\forall$.
A shadowed old binding only adds unnecessary divisions to the partition.
Overwriting it preserves coverage.
Each recursive call has a smaller subformula and finitely many candidates,
so evaluation terminates.

Every finite weak order type is realized in every DLO and represented by integer
ranks among the enumerated maps. Agreement on those maps therefore proves
equivalence. The integers label free-variable order types. They do not restrict
quantifiers to integers. $\square$

\paragraph{Z3 correspondence}
The translation uses real variables and asserts $\alpha\mathbin{\mathrm{XOR}}\beta$,
where $\alpha,\beta$ are the two formulas being compared and XOR is true exactly
when they disagree. Free variables become unconstrained constants. Satisfiability gives an
assignment where the formulas disagree. Unsatisfiability proves universal
equivalence over the reals. Since $(\mathbb{R},<)$ models complete DLO,
this equivalence holds in every DLO model. The argument uses only pure order, without arithmetic,
named numerical constants or an integer domain.

%% file: sections/diverse_supporting_results.tex
\section{Analysis details and results by seed}
\label{app:diverse-details}
The primary estimand, validation-based epoch selection and family-paired
uncertainty procedure were fixed before evaluation. We implement 20,000
multinomial bootstrap resamples of whole families within each evaluation
split. Every source in a selected family retains all its conditions,
presentations and seeds. Primary estimates recompute the equally weighted
mean of the ten cell accuracies in each resample. All-presentations accuracy uses the same cell weights. Subgroup and paired-variant
estimates average their eligible sources directly. The base model is recorded
once per source and is not treated as three independent observations.

Intervals are percentile intervals, conditional on the observed training runs
and inference outputs. The number of resamples, exact implementation and
post-collection subgroup analyses were chosen after outputs were available.
As a multiplicity sensitivity check for the two primary gains, 97.5\%
intervals are $[25.24,41.17]$ points for Nemotron and $[28.26,43.22]$ for Qwen.
Both remain positive. Exploratory subgroup and complexity intervals are
pointwise, without subgroup significance tests.

\begin{table}[H]
\centering\small
\caption{Accuracy on original formulas (\%). Seeds 1--3 are
2026091801--2026091803. Development contains 380 sources from 88 families.
The final set contains 200 sources from 200 families. Base is one evaluation
per source. Mean averages the three trained runs.}
\label{tab:diverse-seeds}
\input{tables/seeds.tex}
\end{table}

\subsection{Training implementation}
\label{app:training-implementation}
The three training seeds were 2026091801, 2026091802 and 2026091803.
Each training example appeared once per epoch in shuffled order. With batches
of 20, the final batch contained ten examples, and two epochs produced 188
updates per run. There was no early stopping based on test outcomes.

Training used Tinker SDK 0.29.0 with cross-entropy loss and Adam updates.
Prompt tokens received weight zero and reference-answer tokens received weight
one, including the end-of-turn token. The learning rate was fixed at
$5\times10^{-5}$. Adam used $\beta_1=0.9$, $\beta_2=0.95$ and
$\epsilon=10^{-12}$, with zero weight decay and
\texttt{grad\_clip\_norm}=0. The LoRA request adapted attention, MLP and
unembedding components with rank 16 and the indicated seed.

These were known client-side settings. The retained records do not specify
the provider's exact layer mapping, LoRA scaling or initialization, so those
details are not inferred here. The frozen runtime record identifies
Transformers 5.17.0, Tokenizers 0.23.2 and Z3 4.16.0.0, together with the
local tokenizer files and their hashes.

Two Qwen training runs were interrupted and replaced with the same prescribed
configuration and seeds. The recovery records and retained outputs are
included in the local audit. The replacements are not additional experimental
seeds.

\begin{table}[H]
\centering\small
\setlength{\tabcolsep}{4pt}
\caption{Output categories on final original formulas, as counts.
Tuned pools three runs for bookkeeping, not for independent-sample inference.
Semantic denotes a contract-valid but inequivalent formula. Format denotes
a parse failure. Contract denotes quantified output or new free variables.
Cut off denotes truncation.}
\label{tab:diverse-quality}
\input{tables/quality.tex}
\end{table}

The 18,300 saved responses include 4,340 validation, 9,120
development-test, 4,800 final-evaluation and 40 compatibility outputs.
In a separate local audit, we matched the saved responses to the raw
records, checked prompt token counts and decoded the output tokens.
We re-scored the saved responses under the frozen output
contract using both semantic verifiers for valid, nontruncated answers.
No verifier disagreements or unresolved scores remain.
We also rechecked the 18,300 classifications using a second parser
and an independent implementation of the order-type check. All
classifications agreed. These checks concern the saved data. They
cannot verify the provider's internal execution.

\begin{table}[H]
\centering\footnotesize
\setlength{\tabcolsep}{3pt}
\caption{Final-set paired correctness measures before and after training (\%). Changed is
the fraction of pairs with different correctness. Conditional loss is the
fraction of originally correct answers that become incorrect. Tuned uses
the pooled loss count divided by the pooled original-correct count over
the three runs. Both measures have pointwise family-bootstrap 95\% intervals.
Rename includes equality recanonicalization. These are descriptive comparisons.}
\label{tab:diverse-reliability}
\input{tables/reliability.tex}
\end{table}

\subsection{Interpreting the no-copy diagnostic}
\label{app:no-copy-diagnostic}
Among the 200 final formulas, 96 have only constant quantified
subformulas. This includes 29 of the 80 no-copy cases. For instance,
in formula~\eqref{eq:both-directions}, the quantified
part is always true even though $z$ occurs in its body. The whole
formula still depends on $x_1$ and $x_2$.

\subsection{Two substitution checks}
\label{app:substitution}
The rule in Section~\ref{sec:substitution} always chooses the free
variable with the smallest index, regardless of its position in the
text. The resulting formula is scored without simplification. On the
development test this rule solves 201 of 380 problems (52.9\%),
compared with 147 of 200 (73.5\%) on the final set. On the 53 final
problems it misses, the estimated fine-tuning gains, with exploratory
95\% family-bootstrap intervals, are 31.45 points ($[20.00,43.08]$) for
Nemotron and 30.82 points ($[18.52,43.03]$) for Qwen.

We also asked what happens if each quantifier ranges only over the
values of \emph{all} the free variables of the input. For each weak
order type we use the assigned values as a finite domain. Existential
quantification takes the disjunction over these values and universal
quantification the conjunction. We compare the resulting truth table
with the target on every type. This is a semantic diagnostic with
no output length limit. For instance, when $x_1<x_2$, neither
$x_1$ nor $x_2$ can witness $\exists z\,(x_1<z\land z<x_2)$.

This restricted evaluation agrees with the target on 173 of 200 final
formulas, including 94 of the 116 nonconstant cases. On the development
test the count is 292 of 380. These checks were made after the
experiment. Neither rule is a general procedure for QE in DLO.

\subsection{Changing the choice of quantifiers}
\label{app:choice}
The exploratory analysis in Section~\ref{sec:substitution} covers
1,960 assignments of quantifiers, counting the 200 originals.
For each assignment we computed the truth table over weak order types
and checked equivalence to the original target with Z3. Both comparisons
used the same parse of each formula. The two checks
agreed in every case. Changing one quantifier at a time changes the
meaning in 118 of 600 positions, spread across 85 formulas. Two further
formulas change meaning only when several quantifiers are changed
together. This gives $85+2=87$ formulas. Of these, 69 have
nonconstant targets.

Why does the substitution rule work on the other 113 formulas?
Rename bound variables to avoid capture and put the formula in negation
normal form. Consider first the version with every quantifier universal
and then the one with every quantifier existential. Both versions are
among the choices just tested, up to moving negations through quantifiers.
For each assignment of the free variables, the truth value obtained
by substituting one free variable for every bound variable lies between
the two values, with false below true. Indeed, universal quantification
implies each instance and each instance implies existential
quantification. Conjunction and disjunction preserve these implications.
Induction on the formula gives the bounds. When the two extremes agree,
substitution yields their common value.

On the 87 remaining originals the paired gains over the starting
checkpoints are 37.16 percentage points for Qwen (95\% interval
$[27.64,46.43]$) and 36.40 for Nemotron ($[26.75,46.00]$).
For these gains and for the differences from the rule, we resampled
the 200 final families as in \ref{app:diverse-details}, taking
the mean over eligible sources in each draw. Each source contributes
the mean of its three trained indicators minus one baseline indicator.
The baseline is either the recorded base answer or the substitution
rule. The intervals are exploratory and conditional on the saved outputs.

\section{Quantifier-count and alternation cells}
\label{Quantifier-count and alternation cells}
\begin{table}[H]
\centering\small
\caption{Fine-tuned accuracy by final-set cell (\%), averaged over three runs.
Intervals resample source families and are pointwise, exploratory intervals.
$Q$ counts quantifiers and $A$ counts the maximum number of existential/universal
switches along a path in negation normal form.}
\label{tab:diverse-cells}
\input{tables/cells.tex}
\end{table}

For the common-support diagnostic, sources are grouped within fixed $Q$ by
formula-node bins of width five, exact free-variable count and target-node
bins of width three. The comparison is $A=Q-1$ versus $A=0$, retaining strata
that contain both. Each stratum's weight is the smaller of its two group
counts. Formula size uses its surface syntax. Target size uses the frozen
reference syntax, rather than a minimum over equivalent formulas. These
post-collection choices make a descriptive support diagnostic, not a causal
adjustment. It retains 8+8 sources for $Q=2$, 8+8 for $Q=3$ and 5+4 for $Q=4$,
out of 20+20 eligible sources in each comparison. Quantifier depth also varies
with alternation and is not separately identified here.

\subsection{Target meanings absent from training}
\label{app:unseen}
On the final sources with unseen target keys, accuracy changes from
9.09\% to 42.42\% for Nemotron and from 0\% to 45.45\% for Qwen. This is an
exploratory group of 33 sources, not a separate prospectively balanced test
of semantic generalization. Its paired gains have pointwise 95\% intervals
of $[16.67,50.00]$ and $[30.30,60.71]$ percentage points, respectively.

\Needspace{33\baselineskip}
\section{Connective profiles}
\label{Connective profiles}
\begingroup
\setlength{\intextsep}{7pt}
\renewcommand{\arraystretch}{0.92}
The three tables group the same 200 formulas in different ways. Accuracy is averaged over the three trained runs.
\begin{table}[H]
\centering\small
\setlength{\tabcolsep}{6pt}
\caption{Fine-tuned accuracy (\%) by total connective occurrences $C$.}
\label{tab:diverse-connectives}
\input{tables/connectives_C.tex}
\end{table}

\begin{table}[H]
\centering\small
\caption{Fine-tuned accuracy (\%) by the number $V$ of distinct connective
types among negation, conjunction, disjunction and implication.}
\label{tab:diverse-variety}
\input{tables/connectives_V.tex}
\end{table}

\begin{table}[H]
\centering\small
\caption{Fine-tuned accuracy (\%) by the number of implications $n_{\to}$.}
\label{tab:diverse-implications}
\input{tables/connectives_implication_count.tex}
\end{table}
\endgroup

%% file: tables/seeds.tex
\begin{tabular}{llrrrrr}
\toprule
Dataset & Model & Base & Seed 1 & Seed 2 & Seed 3 & Mean \\
\midrule
Development & Nemotron & 11.05 & 40.00 & 42.11 & 39.21 & 40.44 \\
Development & Qwen & 8.42 & 52.11 & 56.05 & 54.47 & 54.21 \\
Final & Nemotron & 24.50 & 59.50 & 57.50 & 56.00 & 57.67 \\
Final & Qwen & 24.00 & 62.50 & 60.00 & 57.00 & 59.83 \\
\bottomrule
\end{tabular}

%% file: tables/quality.tex
\begin{tabular}{llrrrrrr}
\toprule
Model & Condition & Outputs & Correct & Semantic & Format & Contract & Cut off \\
\midrule
Nemotron & Base & 200 & 49 & 133 & 4 & 13 & 1 \\
Nemotron & Tuned & 600 & 346 & 254 & 0 & 0 & 0 \\
Qwen & Base & 200 & 48 & 151 & 1 & 0 & 0 \\
Qwen & Tuned & 600 & 359 & 240 & 1 & 0 & 0 \\
\bottomrule
\end{tabular}

%% file: tables/reliability.tex
\begin{tabular}{lllrlrl}
\toprule
Change & Model & Condition & Changed & 95\% CI & Cond. loss & 95\% CI \\
\midrule
Rename & Nemotron & Base & 11.00 & [7.00, 15.50] & 12.24 & [4.00, 22.22] \\
Rename & Nemotron & Tuned & 20.50 & [17.00, 24.17] & 18.21 & [13.57, 23.28] \\
Rename & Qwen & Base & 8.50 & [5.00, 12.50] & 8.33 & [1.85, 16.67] \\
Rename & Qwen & Tuned & 16.00 & [12.67, 19.33] & 13.93 & [9.86, 18.44] \\
Reorder & Nemotron & Base & 16.50 & [11.50, 22.00] & 32.65 & [20.00, 46.34] \\
Reorder & Nemotron & Tuned & 33.50 & [29.16, 38.00] & 30.92 & [24.86, 37.25] \\
Reorder & Qwen & Base & 14.00 & [9.50, 19.00] & 22.92 & [11.63, 35.29] \\
Reorder & Qwen & Tuned & 26.83 & [22.50, 31.33] & 24.23 & [18.57, 30.36] \\
\bottomrule
\end{tabular}

%% file: tables/cells.tex
\begin{tabular}{rrrrlrl}
\toprule
$Q$ & $A$ & $n$ & Nemotron & 95\% CI & Qwen & 95\% CI \\
\midrule
1 & 0 & 20 & 70.00 & [52.94, 85.51] & 66.67 & [49.28, 82.46] \\
2 & 0 & 20 & 63.33 & [47.37, 78.79] & 55.00 & [35.56, 73.81] \\
2 & 1 & 20 & 56.67 & [37.88, 75.00] & 66.67 & [47.62, 84.44] \\
3 & 0 & 20 & 50.00 & [31.11, 68.75] & 68.33 & [48.72, 86.67] \\
3 & 1 & 20 & 56.67 & [39.68, 73.02] & 60.00 & [43.14, 76.47] \\
3 & 2 & 20 & 50.00 & [33.33, 66.67] & 46.67 & [28.79, 64.71] \\
4 & 0 & 20 & 51.67 & [30.77, 72.55] & 61.67 & [43.33, 79.17] \\
4 & 1 & 20 & 51.67 & [33.33, 69.05] & 55.00 & [35.42, 74.36] \\
4 & 2 & 20 & 68.33 & [50.72, 85.19] & 55.00 & [35.19, 74.51] \\
4 & 3 & 20 & 58.33 & [41.18, 75.00] & 63.33 & [45.00, 80.70] \\
\bottomrule
\end{tabular}

%% file: tables/connectives_C.tex
\begin{tabular}{rrrr}
\toprule
$C$ & $n$ & Nemotron & Qwen \\
\midrule
3 & 2 & 33.33 & 50.00 \\
4 & 4 & 50.00 & 33.33 \\
5 & 2 & 66.67 & 66.67 \\
6 & 4 & 58.33 & 75.00 \\
7 & 3 & 66.67 & 77.78 \\
8 & 14 & 61.90 & 52.38 \\
9 & 21 & 68.25 & 69.84 \\
10 & 17 & 78.43 & 70.59 \\
11 & 16 & 62.50 & 52.08 \\
12 & 17 & 52.94 & 58.82 \\
13 & 8 & 58.33 & 58.33 \\
14 & 17 & 41.18 & 54.90 \\
15 & 15 & 42.22 & 44.44 \\
16 & 17 & 56.86 & 60.78 \\
17 & 10 & 46.67 & 56.67 \\
18 & 9 & 48.15 & 62.96 \\
19 & 6 & 66.67 & 61.11 \\
20 & 3 & 66.67 & 100.00 \\
21 & 5 & 66.67 & 53.33 \\
22 & 2 & 33.33 & 66.67 \\
23 & 1 & 100.00 & 66.67 \\
24 & 1 & 100.00 & 100.00 \\
25 & 2 & 100.00 & 66.67 \\
26 & 3 & 22.22 & 66.67 \\
27 & 1 & 33.33 & 33.33 \\
\bottomrule
\end{tabular}

%% file: tables/connectives_V.tex
\begin{tabular}{rrrr}
\toprule
$V$ & $n$ & Nemotron & Qwen \\
\midrule
2 & 1 & 33.33 & 33.33 \\
3 & 41 & 54.47 & 52.85 \\
4 & 158 & 58.65 & 61.81 \\
\bottomrule
\end{tabular}

%% file: tables/connectives_implication_count.tex
\begin{tabular}{rrrr}
\toprule
$n_{\to}$ & $n$ & Nemotron & Qwen \\
\midrule
0 & 14 & 61.90 & 47.62 \\
1 & 22 & 69.70 & 56.06 \\
2 & 40 & 55.83 & 57.50 \\
3 & 32 & 61.46 & 66.67 \\
4 & 43 & 60.47 & 63.57 \\
5 & 21 & 38.10 & 53.97 \\
6 & 14 & 54.76 & 66.67 \\
7 & 8 & 54.17 & 54.17 \\
8 & 5 & 66.67 & 60.00 \\
9 & 1 & 0.00 & 100.00 \\
\bottomrule
\end{tabular}